\documentclass{article}

\usepackage{arxiv}

\usepackage[utf8]{inputenc}
\usepackage[T1]{fontenc}
\usepackage{hyperref}
\usepackage{url}
\usepackage{booktabs}
\usepackage{amsfonts}
\usepackage{amsmath}
\usepackage{nicefrac}
\usepackage{microtype}
\usepackage{graphicx}
\usepackage{natbib}
\usepackage{doi}
\usepackage{makecell}

\title{EdgeTal: On-Device Agentic RAG for Privacy-Preserving Talent Discovery}

\author{
	\href{https://orcid.org/0009-0009-0481-5462}{\includegraphics[scale=0.06]{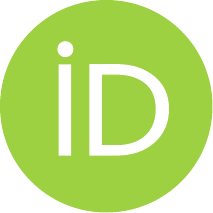}\hspace{1mm}Rathnayake Mudiyanselage M.P.}\thanks{Corresponding author: \texttt{madusanka@knovik.com}} \\
	Knivok Private Limited\\
	Colombo, Sri Lanka \\
	\texttt{madusanka@knovik.com} \\
	\And
	\href{https://orcid.org/0009-0007-8514-3260}{\includegraphics[scale=0.06]{orcid.pdf}\hspace{1mm}Thellapura Arachchilage H.L.} \\
	Knivok Private Limited\\
	Colombo, Sri Lanka \\
	\And
	\href{https://orcid.org/0009-0008-8287-9907}{\includegraphics[scale=0.06]{orcid.pdf}\hspace{1mm}Kandamulla Arachchilage D.U.} \\
	Knivok Private Limited\\
	Colombo, Sri Lanka \\
	\And
	Herath D. \\
	ESOFT Uni\\
	Colombo, Sri Lanka \\
}

\date{September 1, 2026}

\renewcommand{\shorttitle}{EdgeTal: On-Device Agentic RAG}
\renewcommand{\headeright}{Accepted at EICON 2026}

\hypersetup{
pdftitle={EdgeTal: On-Device Agentic RAG for Privacy-Preserving Talent Discovery},
pdfsubject={cs.AI, cs.IR},
pdfauthor={Rathnayake Mudiyanselage M.P., Thellapura Arachchilage H.L., Kandamulla Arachchilage D.U., Herath D.},
pdfkeywords={agentic RAG, edge AI, mobile computing, privacy-preserving AI, talent discovery},
}

\begin{document}
\maketitle

\begin{center}
	\small\itshape
	Accepted and presented at EICON 2026 (ESOFT International Conference), 30 August 2026, ESU Kandy, Sri Lanka. \\
	Recipient of the \textbf{Best Poster Presenter} award, Computer Science, AI \& Information Systems track (Paper ID: FPC53).
\end{center}
\vspace{2mm}

\begin{abstract}
Recruitment professionals increasingly rely on cloud-based Large Language Models to screen and analyse candidate resumes. However, transmitting resumes containing sensitive Personally Identifiable Information to third-party servers introduces significant data protection risks under the General Data Protection Regulation (GDPR) and the California Consumer Privacy Act (CCPA). Current mobile recruitment tools remain limited to keyword-based search, lacking the semantic reasoning needed to match candidates by conceptual fit. This study evaluates the feasibility of performing agentic semantic retrieval and generative candidate analysis entirely on a standard mobile device, eliminating the need for cloud processing while maintaining practical recruitment utility. EdgeTal, a native Android application, was developed implementing an on-device agentic Retrieval-Augmented Generation (RAG) pipeline with three stages: query embedding via Google MediaPipe, vector-based candidate retrieval using ObjectBox with cosine similarity, and generative profile analysis using a quantised Gemma-2B model (Int4). The system was evaluated using the Kaggle Resume Dataset (2,484 entries; N = 1,500 subset for benchmarking) across fifteen semantic queries designed at three abstraction tiers. Retrieval accuracy (Precision@K), latency, and generative output quality (human evaluation using four-dimension Likert-scale ratings with inter-rater reliability) were measured across two device tiers: a Xiaomi Redmi Note 7 (4 GB RAM, Snapdragon 660) representing resource-constrained hardware, and a Google Pixel 7 Pro (12 GB RAM, Tensor G2 with on-device ML acceleration) representing mainstream consumer hardware. Keyword-based search achieved zero Precision@10 on abstract and complex conceptual queries, while semantic search achieved a mean Precision@10 of 0.48 on the same queries. Semantic retrieval completed in under 300 milliseconds on both devices, and human evaluators rated generated candidate analysis reports 4.00/5 on accuracy (Cohen's $\kappa$ = 0.833). On-device agentic RAG presents a viable, privacy-compliant alternative to cloud-based recruitment AI, achieving practical retrieval speeds and useful generative analysis on commodity mobile hardware.
\end{abstract}


\section{Introduction}
\label{sec:introduction}

The rapid advancement of Natural Language Processing (NLP) and Large Language Models (LLMs) has transformed talent acquisition into a semantic information retrieval challenge. Organisations increasingly rely on artificial intelligence to screen large volumes of resumes, identify qualified candidates, and support hiring decisions \citep{gan2024application, saatci2024resume, sarveshwaran2024nlp}. At the same time, recent progress in Small Language Models (SLMs), model compression, and mobile AI optimisation has created new opportunities for deploying intelligent AI systems on consumer devices with limited computational resources \citep{qu2025mobile, zheng2024review, wang2025empowering}.

Despite these advances, most AI-driven recruitment systems still depend on cloud-based processing, requiring sensitive candidate information to be transmitted to external servers. This raises significant concerns related to security, data privacy, and regulatory compliance, particularly under the GDPR \citep{gdpr2016} and the CCPA \citep{ccpa2018}. The European Union AI Act, effective August 2024, further classifies AI in hiring as ``high-risk,'' imposing strict requirements for transparency, bias mitigation, and human oversight \citep{euaiact2024}. In addition, recent developments in agentic AI highlight the importance of autonomous reasoning and adaptive decision-making in real-world AI applications \citep{abouali2025agentic, ferrag2025llm}.

Previous studies have explored on-device AI systems, edge deployment of language models, and the trade-offs of running generative AI on resource-constrained devices \citep{qu2025mobile, tummalapalli2026llm, semerikov2025llm}. However, only limited research has examined how semantic retrieval, Retrieval-Augmented Generation (RAG) \citep{lewis2020retrieval}, and agentic reasoning can work together in real recruitment workflows. In particular, there is limited empirical evidence on whether mobile devices can efficiently process recruitment datasets containing more than 1,500 resumes whilst supporting semantic retrieval, adaptive reasoning, and explainable candidate evaluation. To address this gap, this study introduces EdgeTal, a privacy-preserving recruitment system based on an Agentic RAG framework that combines dense semantic retrieval \citep{karpukhin2020dense}, Retrieval-Augmented Generation \citep{lewis2020retrieval}, and fairness-aware candidate evaluation principles \citep{haryan2025hiring}, operating entirely on-device through a three-stage Plan--Decide--Act architecture without cloud dependency.

\section{Methods}
\label{sec:methods}

\subsection{System Overview}

EdgeTal was developed as a native Android application in Kotlin, implementing an on-device agentic RAG pipeline for privacy-preserving talent discovery. The system was designed to operate entirely on mobile hardware, ensuring that all candidate data, vector embeddings, retrieval operations, and generative analysis remained local to the device without transmission to external servers.

\begin{figure}[ht]
	\centering
	\includegraphics[width=0.9\linewidth]{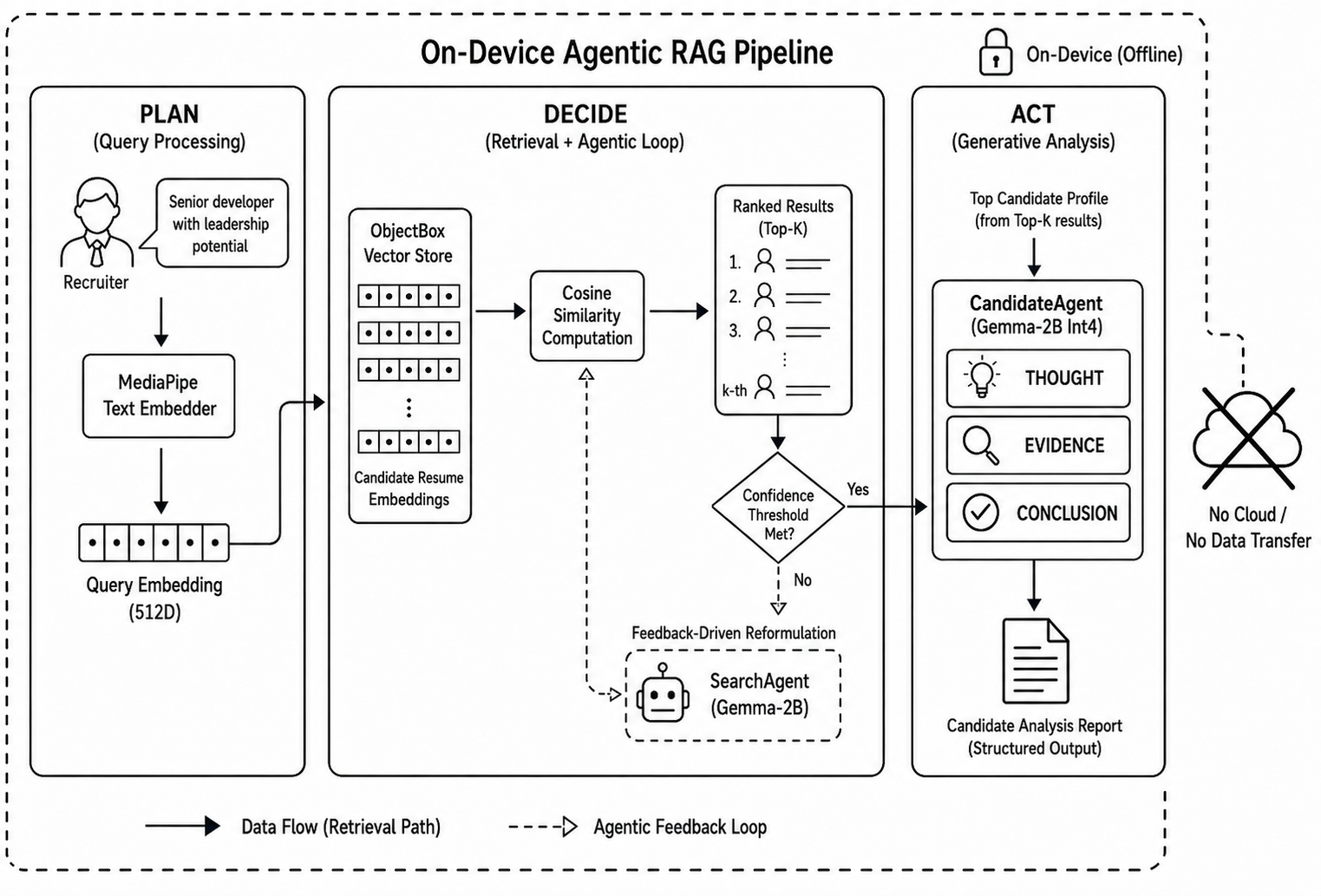}
	\caption{Three-stage Plan--Decide--Act agentic pipeline. All computation, storage, and inference occur on-device; no data crosses a network boundary.}
	\label{fig:architecture}
\end{figure}

The architecture follows a three-stage agentic pipeline (Figure~\ref{fig:architecture}). In the Plan phase, natural language queries are converted into 512-dimensional semantic vectors. In the Decide phase, cosine similarity matching retrieves the top-$K$ candidate segments from a local vector store, with an optional feedback-driven reformulation loop when retrieval confidence is insufficient. In the Act phase, a quantised on-device language model generates structured candidate assessments. The source code and implementation artefacts are publicly available \citep{edgetal2026code}, and a product overview is accessible online \citep{edgetal2026app}.

\subsection{Query Processing (Plan Phase)}

In the Plan phase, natural language queries submitted by the recruiter were converted into dense vector representations using the MediaPipe Text Embedder \citep{lugaresi2019mediapipe}, a TFLite-optimised implementation of the Universal Sentence Encoder \citep{cer2018universal}. The model produced 512-dimensional vectors capturing the semantic meaning of each query. All generated embeddings were L2-normalised prior to storage and comparison, ensuring consistent cosine similarity computation \citep{manning2008introduction}.

\subsection{Candidate Data Processing}

Candidate resumes were sourced from the Kaggle Resume Dataset \citep{gaurav2022resume}, comprising 2,484 entries of unstructured resume text across 24 labelled job categories. A subset of $N = 1{,}500$ resumes was used for the benchmark evaluation.

Each resume was decomposed into five semantic segments: summary, skills, experience, education, and certifications. For each segment, the section type was prepended to the text content (e.g., ``experience: [text]'') to disambiguate segments sharing similar vocabulary across different resume sections. Segments exceeding 512 characters were chunked at sentence boundaries to maintain embedding quality. The same MediaPipe embedding model \citep{lugaresi2019mediapipe} used for query processing was applied to all segments, ensuring that queries and candidate profiles existed within a shared 512-dimensional vector space.

\subsection{Vector Retrieval and Similarity Matching (Decide Phase)}

Both query and candidate segment embeddings were stored locally in an ObjectBox NoSQL database \citep{objectbox2024}. During query execution, the system performed exhaustive cosine similarity computation between the query vector $\mathbf{q}$ and all candidate segment vectors $\mathbf{c}$ \citep{manning2008introduction}:

\begin{equation}
	\text{Similarity}(\mathbf{q}, \mathbf{c}) = \frac{\mathbf{q} \cdot \mathbf{c}}{\lVert\mathbf{q}\rVert \times \lVert\mathbf{c}\rVert}
	\label{eq:cosine}
\end{equation}

A minimum similarity threshold of 0.3 was applied to filter irrelevant results. The system retrieved the top-$K$ (default $K=10$) semantically similar segments, ranked by descending similarity score. Each result was mapped back to its parent resume record, enabling identification of the matched candidate and the specific resume section that contributed to the match.

When retrieval confidence fell below the predefined threshold, a feedback-driven refinement mechanism was triggered. A SearchAgent, powered by the on-device Gemma-2B model, analysed the mismatch between the original query and the retrieved candidate profiles, then generated a reformulated query with improved keywords and semantic specificity. The system automatically re-executed the vector search using the optimised query and presented updated results.

\subsection{Candidate Analysis (Act Phase)}

Following retrieval, the Act phase employed a Candidate Agent implementing chain-of-thought agentic reasoning using a quantised Gemma-2B model (Int4, approximately 1.5 GB) \citep{gemma2024}, deployed on-device via the MediaPipe LLM Inference API \citep{lugaresi2019mediapipe}. Inference parameters were set to 256 maximum output tokens, top-$K$ sampling of 40, temperature of 0.7, and a fixed random seed of 42 for reproducibility.

The Candidate Agent executed a structured three-step reasoning process for each evaluation:
\begin{enumerate}
	\item \textbf{THOUGHT}: Identification of core technical requirements from the role description.
	\item \textbf{EVIDENCE}: Extraction of specific evidence from the candidate's resume data that matched or contradicted the identified requirements.
	\item \textbf{CONCLUSION}: A final recommendation (Yes / No / Maybe) with a summary justification.
\end{enumerate}

This structured prompting approach produced explainable candidate assessments, exposing the reasoning chain behind each recommendation.

\subsection{Performance Instrumentation}

All pipeline stages were instrumented using a centralised performance monitor that programmatically captured three categories of metrics: ingestion latency (time to segment and embed each resume), retrieval latency (time to execute vector search against the candidate pool), and agentic reasoning latency (time to generate the structured THOUGHT/EVIDENCE/CONCLUSION analysis). All metrics were persisted locally on-device, ensuring that no benchmarking data left the device and enabling systematic collection of empirical data across experimental conditions without manual measurement.

\subsection{Evaluation Protocol}

\subsubsection{Retrieval Accuracy}

Retrieval performance was evaluated using Precision@$K$ ($K=5$ and $K=10$), measuring the proportion of relevant candidates within the top-$K$ results. A result was classified as relevant if the ground-truth job category of the matched resume corresponded to the target category of the query. Fifteen queries were designed across three abstraction tiers: direct semantic (keyword-adjacent), abstract intent (no keyword overlap), and complex multi-attribute (realistic recruiter queries). A keyword-based baseline search was implemented for comparison, using case-insensitive substring matching across resume fields.

\subsubsection{Latency and Scalability}

System performance was evaluated by measuring retrieval latency at $N = 1{,}500$ resume embeddings on both devices. Cold-start queries (first query per session) were recorded separately and excluded from mean latency calculations. Two independent runs were conducted on the Pixel~7~Pro to assess measurement consistency.

\subsubsection{Generative Analysis Evaluation}

The quality of generated candidate analysis reports was evaluated through human assessment. Twenty candidate profiles, stratified across ten job categories, were evaluated by two independent raters using a four-dimension Likert scale (1--5): relevance, accuracy, completeness, and actionability. Inter-rater reliability was assessed using Cohen's $\kappa$ \citep{cohen1960coefficient}.

\subsubsection{Experimental Setup}

Experiments were conducted across two device configurations: a Xiaomi Redmi Note 7 (4 GB RAM, Snapdragon 660, Android 10) representing resource-constrained hardware, and a Google Pixel 7 Pro (12 GB RAM, Tensor G2, Android 14) representing mainstream consumer hardware with on-device ML acceleration. Device manufacturer, model, and operating system version were automatically logged with every recorded metric. All experiments were performed in a fully offline environment with aeroplane mode enabled, ensuring measurement consistency and reproducibility across all experimental runs.

\section{Results}
\label{sec:results}

\subsection{Retrieval Latency}

Table~\ref{tab:latency} presents the mean retrieval latency across five benchmark queries executed on both devices with a dataset of $N = 1{,}500$ resume embeddings. Results for the Pixel~7~Pro represent the mean of two independent runs.

\begin{table}[h]
	\caption{Mean retrieval latency by search method ($N = 1{,}500$)}
	\centering
	\begin{tabular}{lccc}
		\toprule
		Search method & Pixel 7 Pro (ms) & Redmi Note 7 (ms) & Performance delta \\
		\midrule
		Keyword baseline       & 518 & 1{,}613 & 3.1$\times$ \\
		Static semantic search & 90  & 264     & 2.9$\times$ \\
		Raw vector search      & 18  & 17      & 1.1$\times$ \\
		\bottomrule
	\end{tabular}
	\label{tab:latency}
\end{table}

Static semantic search (full pipeline including query embedding, vector retrieval, and metadata resolution) was 5.8$\times$ faster than keyword matching on the Pixel~7~Pro and 6.1$\times$ faster on the Redmi Note~7. Both devices maintained semantic retrieval latency well below the 500\,ms interactive response threshold \citep{nielsen1993usability}. Raw vector search (cosine similarity computation only) remained under 20\,ms on both devices, indicating that the similarity matching operation was hardware-agnostic at this dataset scale.

Table~\ref{tab:perquery} presents the per-query breakdown, illustrating latency variation across query types.

\begin{table}[h]
	\caption{Per-query retrieval latency ($N = 1{,}500$)}
	\centering
	\footnotesize
	\setlength{\tabcolsep}{4pt}
	\begin{tabular}{lcccc}
		\toprule
		Query & \makecell{Pixel\\keyword (ms)} & \makecell{Pixel\\semantic (ms)} & \makecell{Redmi\\keyword (ms)} & \makecell{Redmi\\semantic (ms)} \\
		\midrule
		Q1: Android Developer                                   & 512 & 183 & 1{,}491 & 504 \\
		Q2: Building scalable mobile architectures              & 485 & 43  & 1{,}008 & 135 \\
		Q3: Senior Kotlin developer, Clean Architecture         & 523 & 59  & 1{,}322 & 139 \\
		Q4: Data Scientist with Python and ML                  & 527 & 72  & 2{,}100 & 353 \\
		Q5: High-volume data processing and cloud               & 544 & 91  & 2{,}145 & 189 \\
		\bottomrule
	\end{tabular}
	\label{tab:perquery}
\end{table}

The first query of each benchmark run (Q1) consistently exhibited higher latency due to cold-start initialisation of the embedding model. Excluding cold-start queries, all semantic search operations completed under 200\,ms on both devices. Keyword baseline latency on the Redmi Note~7 showed greater variance (1,008 to 2,145\,ms), attributed to garbage collection pressure and background process interference on the memory-constrained device (4\,GB RAM). By contrast, keyword latency on the Pixel~7~Pro remained stable (478 to 548\,ms), reflecting the benefit of 12\,GB RAM headroom.

\subsection{Agentic Reformulation Performance}

The feedback-driven reformulation mechanism was evaluated across both devices. The SearchAgent, powered by the on-device Gemma-2B model (Int4), was triggered when initial retrieval confidence fell below a predefined threshold.

\begin{table}[h]
	\caption{Agentic reformulation latency}
	\centering
	\begin{tabular}{lcc}
		\toprule
		Metric & Pixel 7 Pro & Redmi Note 7 \\
		\midrule
		Trigger rate                                & 0--40\% across runs & 40\% \\
		Mean reformulation latency (when triggered) & 5.5\,s              & 39.6\,s \\
		Performance delta                           & ---                 & 7.2$\times$ slower \\
		Successful query improvement                & 1/2 triggered       & 1/2 triggered \\
		\bottomrule
	\end{tabular}
	\label{tab:agentic}
\end{table}

The agentic reformulation revealed the most significant hardware performance gap between the two devices. The Tensor~G2 processor in the Pixel~7~Pro completed LLM inference in approximately 5.5 seconds, while the Snapdragon~660 in the Redmi Note~7 required approximately 39.6 seconds for the same operation, representing a 7.2$\times$ performance difference. This gap substantially exceeded the 2.9$\times$ difference observed for static semantic search, confirming that generative inference is the primary computational bottleneck in the agentic pipeline.

The reformulation trigger rate varied between 0\% and 40\% across experimental runs, indicating sensitivity to retrieval quality near the confidence boundary. When triggered, the agent produced more specific queries in 50\% of cases (e.g., expanding ``Android Developer'' to include device specialisation keywords). In the remaining cases, the model returned the original query unchanged or produced verbose output that did not improve retrieval precision. Notably, 60\% of queries did not trigger reformulation on either device, confirming that the agentic loop adds computational overhead only when retrieval confidence is insufficient.

Across both devices, semantic retrieval provided order-of-magnitude improvements over keyword matching regardless of hardware class, while generative reasoning remained the primary performance differentiator between ML-optimised and general-purpose mobile processors. The Redmi Note~7, despite being a budget device released in 2019, maintained static semantic search latency under 500\,ms for all queries, confirming that the core retrieval pipeline is feasible on resource-constrained hardware.

\subsection{Retrieval Accuracy}

Table~\ref{tab:precision} presents the Precision@10 results across 15 benchmark queries, grouped by abstraction tier.

\begin{table}[h]
	\caption{Precision@10 by query tier and search method}
	\centering
	\begin{tabular}{lccc}
		\toprule
		Tier & Keyword P@10 & Semantic P@10 & Agentic P@10 \\
		\midrule
		Tier 1: Direct semantic (5 queries)        & 0.64 & 0.32 & 0.44 \\
		Tier 2: Abstract intent (5 queries)        & 0.00 & 0.48 & 0.48 \\
		Tier 3: Complex multi-attribute (5 queries) & 0.00 & 0.48 & 0.48 \\
		\midrule
		Overall (15 queries)                       & 0.21 & 0.43 & 0.47 \\
		\bottomrule
	\end{tabular}
	\label{tab:precision}
\end{table}

Keyword-based search achieved zero precision across all ten Tier 2 and Tier 3 queries, returning no relevant candidates for abstract queries such as ``Managing complex technical teams'' or ``Building scalable mobile architectures.'' Semantic search retrieved relevant candidates for 8 of these 10 queries, achieving a mean Precision@10 of 0.48. This result confirms that semantic retrieval identifies candidates that keyword matching misses entirely when recruiter queries use conceptual rather than literal language.

For direct semantic queries (Tier 1), keyword search outperformed semantic retrieval (0.64 vs. 0.32). This reversal is expected: queries such as ``Data Scientist'' and ``Android Developer'' contain exact category labels present in the dataset, favouring substring matching. Semantic search distributed results across related but non-target categories, reducing precision for these literal queries.

Agentic reformulation marginally improved overall precision from 0.43 to 0.47, with the most notable improvement on ``Android Developer'' (0.40 to 1.00 after query expansion). For the remaining queries, the agentic loop matched but did not exceed static semantic precision, consistent with the reformulation quality constraints observed in Section~\ref{sec:results}.2.

Three queries returned zero precision across all methods (Database Administrator, HR Officer, Securing cloud infrastructure), attributed to category label mismatches between the ground-truth labels and the embedding model's semantic representation of these domains. These cases highlight a limitation of the 512-dimensional embedding space for domain-specific terminology.

\subsection{Human Evaluation of Generative Analysis}

Twenty candidate analysis reports generated by the on-device Gemma-2B model were evaluated by two independent raters: one from engineering and one from HR at Knivok Private Limited. Each report was rated on a 5-point Likert scale across four dimensions \citep{cohen1960coefficient}.

\begin{table}[h]
	\caption{Human evaluation results ($N = 20$ reports, 2 evaluators)}
	\centering
	\begin{tabular}{lcccl}
		\toprule
		Dimension      & Mean score & Std.\ dev. & Cohen's $\kappa$ & Interpretation \\
		\midrule
		Relevance      & 3.95/5 & 0.71 & 0.840 & Almost perfect \\
		Accuracy       & 4.00/5 & 0.68 & 0.833 & Almost perfect \\
		Completeness   & 3.38/5 & 0.63 & 0.737 & Substantial \\
		Actionability  & 3.77/5 & 0.62 & 0.735 & Substantial \\
		\bottomrule
	\end{tabular}
	\label{tab:human}
\end{table}

Accuracy achieved the highest mean score (4.00/5), indicating that the model's factual claims were predominantly grounded in resume content. Relevance scored comparably (3.95/5), confirming that generated reports addressed skills and attributes present in the candidate's profile rather than hallucinated content. Actionability (3.77/5) demonstrated that reports provided practical screening value, though evaluator comments noted that gap analysis and shortlist guidance were sometimes insufficient for confident hiring decisions. Completeness received the lowest mean score (3.38/5), reflecting that reports frequently covered key profile elements but lacked depth across all sections.

Inter-rater reliability was almost perfect for relevance ($\kappa = 0.840$) and accuracy ($\kappa = 0.833$), and substantial for completeness ($\kappa = 0.737$) and actionability ($\kappa = 0.735$). The higher agreement on factual dimensions (relevance, accuracy) compared to evaluative dimensions (completeness, actionability) is consistent with the greater subjectivity inherent in assessing depth and decision utility.

\section{Discussion}
\label{sec:discussion}

The benchmark results confirm that an end-to-end Agentic RAG pipeline can execute entirely on commodity mobile hardware, maintaining practical retrieval speeds while preserving complete data locality. However, the results also reveal important performance boundaries and trade-offs that warrant examination.

\subsection{Retrieval Performance and the Hardware Gap}

Static semantic search outperformed keyword matching by a factor of 5.8$\times$ on the Pixel~7~Pro and 6.1$\times$ on the Redmi Note~7 at $N = 1{,}500$ embeddings. Notably, the raw vector search component (cosine similarity computation) showed negligible variation between devices (18\,ms vs.\ 17\,ms), indicating that the mathematical operations underlying semantic retrieval are not bottlenecked by processor class at this dataset scale. The performance gap between devices was instead dominated by query embedding generation and metadata resolution, operations that benefit from the Tensor~G2's dedicated ML acceleration.

All semantic queries, excluding cold-start initialisations, completed under 200\,ms on both devices \citep{nielsen1993usability}, confirming that semantic retrieval does not require cloud-class hardware to achieve practical usability.

\subsection{Agentic Reformulation: Capability versus Cost}

The feedback-driven reformulation mechanism demonstrated the most significant hardware performance gap in the evaluation, with the Redmi Note~7 requiring 7.2$\times$ longer than the Pixel~7~Pro for LLM-based query reformulation (39.6\,s vs.\ 5.5\,s). This disparity exceeds the 2.9$\times$ gap observed for static retrieval, confirming that generative inference represents the primary computational constraint in the agentic pipeline.

The reformulation trigger rate (0--40\% across runs) and the 50\% successful improvement rate indicate that the agentic loop functions as intended at a system level, but the generative quality of the quantised 2B-parameter model constrains its practical reliability. In some cases, the model produced verbose or unchanged output rather than meaningfully improved queries. This finding suggests that effective on-device query reformulation may require either larger quantised models on ML-optimised hardware (e.g., Gemma-7B at Int4 on Tensor~G2-class devices) or more constrained prompting strategies that limit output variability on resource-constrained devices.

The observation that 60\% of queries did not trigger reformulation is itself a positive architectural outcome. The confidence threshold mechanism successfully prevented unnecessary LLM inference for queries where initial retrieval quality was sufficient, avoiding computational overhead on resource-constrained devices.

\subsection{Privacy by Architecture}

EdgeTal achieves regulatory compliance through architectural design rather than organisational policy. All pipeline stages, including query embedding, candidate retrieval, similarity scoring, and generative analysis, execute locally on the device. No candidate data, query content, or analysis output is transmitted to external servers at any point. This approach eliminates an entire category of compliance risk associated with cloud-based recruitment platforms, where resume data must traverse third-party infrastructure.

The practical implication is that organisations operating under strict data protection requirements \citep{gdpr2016, ccpa2018} may reduce the compliance burden associated with cross-border data transfer, as no transfer occurs. The EU AI Act \citep{euaiact2024}, which classifies AI in hiring as high-risk, further reinforces the value of architectures that maintain full data locality and processing transparency.

\subsection{Limitations}

Several limitations constrain the generalisability of these findings. The evaluation was conducted using a single publicly available dataset (Kaggle Resume Dataset) \citep{gaurav2022resume}, which may not reflect the structural diversity and quality variation present in real-world recruitment data. The latency benchmark comprised five queries, while retrieval accuracy was evaluated across fifteen queries. Although the accuracy evaluation provided broader coverage, the latency sample remains limited in statistical power. The agentic reformulation was triggered on only two of five latency queries, yielding an insufficient sample to draw robust conclusions about reformulation effectiveness. Finally, the scalability of the system beyond $N = 1{,}500$ embeddings has not been empirically characterised, and latency behaviour at larger dataset scales remains an open question.

\section{Conclusions}
\label{sec:conclusions}

This study presented EdgeTal, an on-device Agentic RAG system for privacy-preserving talent discovery on commodity mobile hardware. The empirical evaluation across two device tiers confirmed four principal findings.

First, semantic retrieval achieved a 5.8$\times$ to 6.1$\times$ latency improvement over keyword-based matching, with all queries completing under 200\,ms on both devices after cold-start initialisation. Raw vector search latency remained under 20\,ms regardless of hardware class, confirming that cosine similarity computation at $N = 1{,}500$ embeddings is not constrained by mobile processor architecture.

Second, retrieval accuracy evaluation across 15 queries demonstrated that keyword-based search achieved zero precision on all abstract and complex queries (Tiers 2 and 3), while semantic search achieved a mean Precision@10 of 0.48 on the same queries. This confirms that on-device semantic retrieval identifies relevant candidates that keyword matching misses entirely when queries use conceptual language.

Third, the feedback-driven agentic reformulation mechanism operated as designed, selectively triggering LLM-based query expansion only when initial retrieval confidence was insufficient. The reformulation stage revealed the most significant hardware dependency in the pipeline, with the constrained device (Redmi Note~7) requiring 7.2$\times$ longer than the ML-optimised device (Pixel~7~Pro) for generative inference. This finding identifies on-device LLM inference, rather than vector retrieval, as the primary scalability bottleneck for agentic edge AI systems.

Fourth, by executing all pipeline stages locally, EdgeTal demonstrated that GDPR and CCPA compliance can be achieved through architectural design, eliminating the data transfer risks inherent in cloud-based recruitment AI platforms.

These results provide empirical evidence that agentic semantic retrieval, a capability conventionally associated with cloud-scale infrastructure, is computationally feasible on standard mobile devices. The system offers a practical blueprint for privacy-first AI applications in the HR technology domain.

Future work should address two areas identified as limitations in this study: deployment of larger quantised models on ML-optimised hardware (e.g., Gemma-7B at Int4) to improve agentic reformulation reliability, and a longitudinal field study with practising recruiters to validate EdgeTal's utility in real-world hiring workflows.

\section*{Acknowledgements}
The authors acknowledge the engineering and HR teams of Knivok Private Limited for their participation in the human evaluation of the generative analysis component. No external research funding was received for this work.

\bibliographystyle{unsrtnat}
\bibliography{references}

\end{document}